\documentclass[letterpaper,journal]{IEEEtran}

\usepackage{amsmath,amsfonts}
\usepackage{algorithmic}
\usepackage{algorithm}
\usepackage{array}
\usepackage[caption=false,font=normalsize,labelfont=sf,textfont=sf]{subfig}
\usepackage{textcomp}
\usepackage{stfloats}
\usepackage{url}
\usepackage{verbatim}
\usepackage{graphicx}
\usepackage{cite}
\usepackage{xcolor,multirow,colortbl,tabularx}
\usepackage{booktabs}
\newcommand{\tablenote}[1]{%
  \par\smallskip
  \begin{minipage}{\linewidth}
    \raggedright\scriptsize #1\par
  \end{minipage}%
}

\begin{document}

\title{3D Feature Interaction: How Local Cross-View Exchange Supports Voxel Reconstruction}
\author{Qiang~Yang and Fangyuan~Li%
\thanks{Qiang Yang and Fangyuan Li contributed equally to this work and share first authorship.}%
\thanks{Qiang Yang is with Harbin Institute of Technology, Harbin, China (e-mail: 25B904038@stu.hit.edu.cn).}%
\thanks{Fangyuan Li is with the School of Astronautics, Harbin Institute of Technology, No.~92, Xidazhi Street, Nangang District, Harbin 150001, China, and with Shanghai Innovation Institute, No.~3, Lane~699, Huafa Road, Xuhui District, Shanghai 200233, China (e-mail: lifangyuan0212@gmail.com).}%
\thanks{This work has been submitted to the IEEE for possible publication. Copyright may be transferred without notice, after which this version may no longer be accessible.}}

\markboth{Preprint}%
{Yang and Li: 3D Feature Interaction for Voxel Reconstruction}

\maketitle

\begin{abstract}
Multi-view voxel reconstruction from sparse images requires integrating complementary observations of neighboring object parts across viewpoints. We propose 3D Feature Interaction (3DFI), a modular fusion method that uses learned queries to map per-view image features onto a shared canonical grid without camera poses. Local attention in regular and shifted volumetric windows jointly exchanges information across views and neighboring grid locations before view fusion. A gated retrieval branch enriches the fused grid with fine-grained convolutional features. On ShapeNet, our models trained with three and eight views together surpass the strongest reported baselines across all nine evaluated view counts, improving intersection over union (IoU) by 2.87--3.97 percentage points. With only four input views, 3DFI surpasses the strongest compared result obtained with twenty views. Integrating the proposed interaction mechanism into existing transformer-based and convolutional architectures improves voxel reconstruction accuracy, and its adaptation to calibrated multi-view stereo further demonstrates its transferability.
\end{abstract}

\begin{IEEEkeywords}
  Cross-view attention, multi-view image representation, multi-view stereo, voxel reconstruction.
\end{IEEEkeywords}

\section{Introduction}
\label{sec:introduction}

\IEEEPARstart{M}{ulti-view} three-dimensional (3D) reconstruction converts images acquired from different viewpoints into a geometric representation for applications such as immersive visualization and image-based modeling. Voxel reconstruction provides an explicit spatial structure for geometric reasoning~\cite{WOS:000387959201101,3Dr2n2,lsm}. Reconstructing objects from few unposed images is particularly challenging because self-occlusion limits the available geometric evidence, while collecting additional views increases acquisition effort.

Complementary observations depend on the spatial configuration of object parts. For example, evidence for two overlapping chair legs and the gap between them may come from different viewpoints. Existing reconstruction methods address this problem at different stages. Pix2Vox~\cite{9009507} and Pix2Vox++~\cite{xie_pix2vox_2020} combine per-view occupancy predictions using learned spatial weights. UMIFormer~\cite{10378126} and LRGT~\cite{Long-Range-Group-trans} learn dependencies among image patches and merge the resulting features before voxel decoding. More recently, VIPNet~\cite{ye2024vipnet} incorporates estimated viewpoint information and retrieved shape priors, while M3RCS~\cite{li2026m3rcs} uses a learned shape prior to refine cross-view correspondence under self-occlusion. These approaches motivate us to retain evidence from each view on a shared 3D grid and investigate how neighboring regions of the object can exchange this evidence before view fusion.

We address this question by separating shared spatial indexing from view fusion. A canonical grid with one feature per view at each cell lets a spatial neighborhood jointly access observations that may be visible in different images. Camera-based methods have demonstrated the value of reasoning over spatially aligned evidence~\cite{tyszkiewicz2022raytran,stier2021vortx,mahmud2022vpfusion}. Our key design is a learned canonical index for unposed images, coupled with local attention over the joint view and spatial dimensions before the view-specific features are aggregated.

\begin{figure}[t]
  \centering
  \includegraphics[width=\columnwidth]{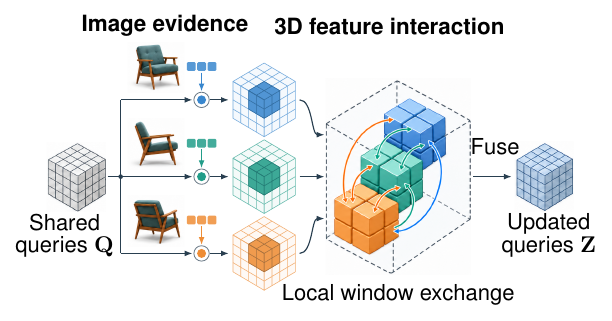}
  \caption{From shared queries $\mathbf Q$ to a fused grid $\mathbf Z$. Each query reads one feature per view. Shifting the windows in the second interaction block connects regions separated by the first partition. View Consensus then combines the views at each grid location.}
  \label{fig:canvex-intro}
\end{figure}

We introduce 3D Feature Interaction (3DFI), illustrated in Fig.~\ref{fig:canvex-intro}. Shared learned queries independently map per-view image features onto a common 3D grid. Regular and shifted 3D windows exchange information across views and neighboring cells while retaining view identities. View aggregation yields one feature per location. A gated branch retrieves complementary convolutional features for fine geometric detail before progressive voxel decoding. The modular image-token interface accommodates general-purpose pretrained visual encoders.

Parameter-matched ablations with two encoders test the effect of spatial locality by shuffling spatial neighborhoods while preserving the shared query index across views. Integration into existing voxel reconstruction architectures and a calibrated stereo pipeline further evaluates the transferability of the interaction design.

Our contributions are as follows.
\begin{itemize}
  \item We develop a canonical 3D feature interaction module that jointly attends to neighboring volumetric locations across views before view fusion. The design uses learned spatial queries without camera poses and is compatible with different image encoders.
  \item Together, the proposed models, 3DFI and 3DFI+, lead the compared methods in intersection over union (IoU) and F-score at all nine tested view counts on ShapeNet~\cite{chang2015shapenet}. Experiments with two encoders examine the roles of spatial locality, fusion order, query resolution, and detail retrieval.
  \item Integration into transformer-based LRGT and convolutional Pix2Vox++ improves three-view IoU by approximately 1.5 percentage points over the published baselines.
  \item We adapt 3DFI to TransMVSNet~\cite{ding2022transmvsnet} and reduce overall point-cloud error on DTU~\cite{jensen2014dtu} at both tested resolutions, demonstrating the applicability of the interaction design to calibrated multi-view stereo.
\end{itemize}

Code is available at \url{https://github.com/yzmengnan/3DFI}.

\section{Related Work}
\label{sec:related-work}

\subsection{Aggregation in Multi-View Voxel Reconstruction}

3D-R2N2~\cite{3Dr2n2} uses recurrent aggregation before decoding, while AttSets~\cite{Yang_2019-attention1} introduces order-invariant attention-weighted set aggregation. Subsequent methods exploit volumetric features for spatial fusion. Pix2Vox~\cite{9009507} predicts a coarse volume from each image and estimates spatially varying fusion weights. Pix2Vox++/A~\cite{xie_pix2vox_2020} derives these weights from decoder features at different receptive fields and refines the fused result. GARNet~\cite{zhu_garnet_2023} additionally conditions the weights on a global representation and employs a residual U-Net for refinement. TMVNet~\cite{peng2022tmvnet} combines image-level transformer interaction with convolutional fusion of per-view volumes, and MA-R~\cite{lee2024mar} uses multi-head attention to refine the fused volume. MEGNet~\cite{shi2025megnet} supplements image features with edge information.

In per-view decoding architectures, contextual aggregation primarily operates on coarse occupancy predictions. 3DFI introduces attention across views and spatial neighbors into the intermediate 3D grids before occupancy prediction. Integration into Pix2Vox++ allows a direct architectural comparison within this family.

\subsection{Image-Token Interaction and Shape Priors}

Transformer-based reconstruction methods learn associations between image features and volumetric outputs. EVolT~\cite{EVOLT} formulates the problem as image-to-volume sequence prediction. 3D-RETR~\cite{3d-retr} adopts a transformer decoder to construct voxel features, while LegoFormer~\cite{yagubbayli2022legoformertransformersblockbyblockmultiview} represents shapes using factorized volumetric components. The Octree Generating Network~\cite{tatarchenko2017ogn} addresses output resolution using a hierarchical spatial representation.

UMIFormer~\cite{10378126} groups features by similarity across images, LRGT~\cite{Long-Range-Group-trans} groups spatially distributed image tokens, and DGMA~\cite{kalitsios2024dgma} groups patches by attention scores. WGA-SWIN~\cite{wga-swin} applies attention to tokens from common image-plane windows across views in its encoder and uses volumetric Swin blocks during decoding. 3DFI adapts the shifted-window principle of Swin Transformer~\cite{liu2021swin} to learned canonical grids, where each local attention window jointly processes neighboring 3D locations from all views before fusion.

Shape priors help compensate for sparse observations and occlusion. SSP3D~\cite{xing2022ssp3d} learns shape prototypes, and CPG3D~\cite{nie2023cpg3d} retrieves related shapes to enrich input features. VIPNet~\cite{ye2024vipnet} predicts viewpoint information and retrieves prior volumes from a dictionary to condition per-view decoding. The closely related M3RCS~\cite{li2026m3rcs} uses prototype-based global semantics from multiple views to construct a shape prior, which conditions correspondence learning before fine-grained voxel reconstruction. It focuses on improving associations through information inferred about self-occluded regions. 3DFI focuses on the spatial organization of cross-view evidence and retains the separate view features until neighboring locations have interacted on the 3D grid. Section~\ref{sec:analysis-interaction} examines this design through spatial controls.

Viewpoint selection constitutes another complementary direction. Zhang \emph{et al.}~\cite{zhang2025projections} synthesize training views exposing regions with high reconstruction errors. Our view-count and view-selection experiments examine how local spatial interaction behaves under different observation budgets.

\begin{figure*}[t]
  \centering
  \includegraphics[width=\textwidth]{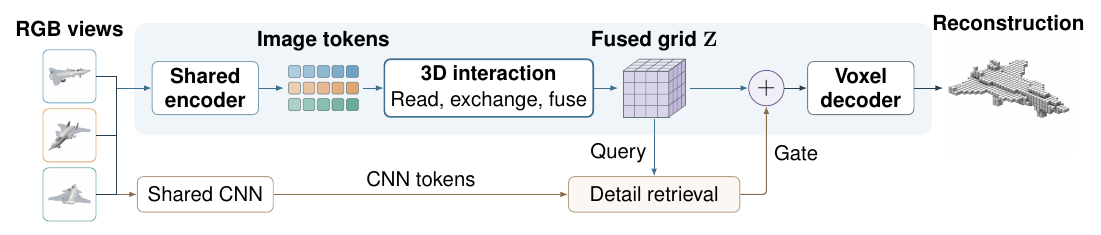}
  \caption{3DFI reconstruction pipeline. The upper branch maps image tokens to per-view grids, applies local 3D feature interaction, and fuses the views. The fused grid $\mathbf Z$ queries the convolutional features in the lower branch. A learned gate controls their contribution to the decoder input.}
  \label{fig:a21-overview}
\end{figure*}

\subsection{Geometry-Aware Fusion and Visual Foundation Models}

Camera geometry can establish spatial correspondences explicitly. RayNet~\cite{raynet:000457843604005} learns evidence along camera rays for occupancy reasoning, DeepMVS~\cite{DeepMVS000457843602098} estimates disparity through plane-sweep volumes, and the learned multi-view stereo machine~\cite{lsm} unprojects features into volumes. RayTran~\cite{tyszkiewicz2022raytran} exchanges information between image and scene features through camera rays. VoRTX~\cite{stier2021vortx} transforms projected features across views at each voxel, then integrates the views for spatial processing. VPFusion~\cite{mahmud2022vpfusion} is particularly relevant because it retains per-view feature volumes and interleaves spatial reasoning with view association, incorporating pixel-aligned features for local detail. VolRecon~\cite{ren2023volrecon} processes projected features along camera rays, while H3R~\cite{jia2025h3r} aligns features via depth hypotheses for camera-conditioned reconstruction. These approaches use explicit projection or camera-conditioned alignment. For pose-free voxel reconstruction, we use learned queries to create the shared grid. Each local attention block jointly processes both the view and spatial dimensions, retaining a distinct feature for every view at each grid location until view fusion.

Large-scale visual pretraining offers geometric cues. DINOv2~\cite{oquab2023dinov2} provides transferable image descriptors, and El Banani \emph{et al.}~\cite{banani2024probing} show that geometry within images and consistency across views are distinct capabilities of visual foundation models. VGGT~\cite{wang2025vggt} employs DINOv2 tokenization and alternates within-image and global attention for camera, depth, and point-map prediction. We investigate local volumetric interaction for object occupancy prediction across several pretrained encoders, separating the architectural study from encoder selection.

Robust feature matching is also a central problem in calibrated multi-view stereo. TransMVSNet~\cite{ding2022transmvsnet} applies intra-image and inter-image attention to enrich features before cost-volume construction. GA-MVS~\cite{liu2024gamvs} learns geometry-enhanced features and adaptive supervision to improve matching in difficult regions, and SR-MVSNet~\cite{liu2025srmvsnet} combines cross-view matching with structural consistency in depth super-resolution. Our stereo adaptation studies local 3D feature interaction as a replacement for cross-view attention in the feature-matching transformer while retaining the calibrated depth estimation pipeline.

\section{Method}

\noindent\textbf{Problem Formulation.}
Given $V$ RGB images $\mathcal{I}=(I_v)_{v=1}^{V}$ of a static object, with $I_v\in\mathbb{R}^{H\times W\times 3}$, we predict a binary occupancy grid $Y\in\{0,1\}^{R\times R\times R}$ in the canonical object frame. Without camera poses, the model estimates the occupancy probability of each voxel as
\begin{equation}
  \widehat{Y}=f_{\theta}(\mathcal{I})\in[0,1]^{R\times R\times R}.
  \label{eq:voxel-reconstruction}
\end{equation}

\noindent\textbf{Overview.}
As shown in Fig.~\ref{fig:a21-overview}, the shared image encoder produces one token sequence per view. The \emph{Canonical Query Bank} maps these sequences to $V$ grids with identical spatial indices. Two local attention blocks update them jointly, \emph{View Consensus} fuses the views, and \emph{CNN Detail Retrieval} enriches the fused grid with convolutional neural network (CNN) features. The decoder predicts occupancy without a separate refinement network.

\subsection{Canonical 3D Feature Interaction and Fusion}
\label{sec:canonical-fusion}

\begin{figure*}[t]
  \centering
  \includegraphics[width=\textwidth]{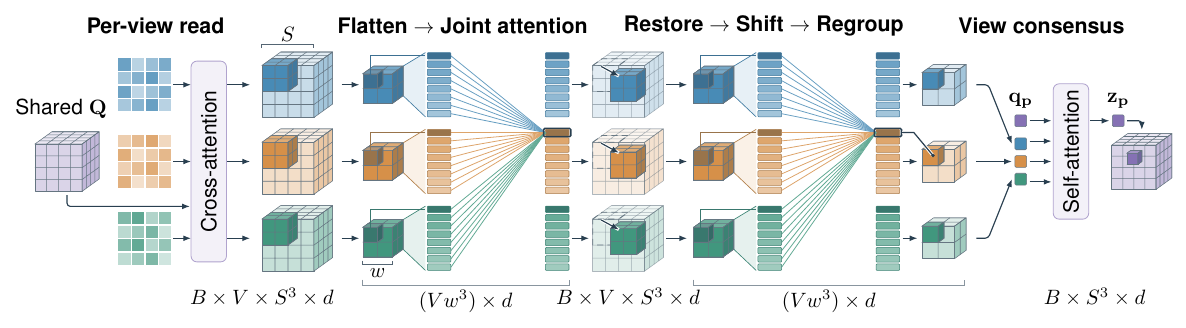}
  \caption{Cross-view exchange on a grid of side $S$ with windows of side $w$ ($S=4$, $w=2$ for illustration). Each bracket shows one window for one object. Each view contributes $w^3$ tokens to the joint sequence. Lines trace the inputs to one output token. After restoring the full grids, a one-cell shift along each axis brings cells from eight neighboring windows together. View Consensus fuses the views at each location after the shift is reversed.}
  \label{fig:canvex-spatial-fusion}
\end{figure*}

Fig.~\ref{fig:canvex-spatial-fusion} illustrates the two operations that determine which features interact. The query index identifies a common location across views, and the window partition defines its spatial neighborhood.

\subsubsection{Canonical Queries and Per-View Evidence}

We index an image token by its location in the image plane, which varies with viewpoint. We introduce a shared set of queries indexed by locations in the canonical object volume. Let $\Omega=\{0,\ldots,S-1\}^{3}$ denote the query grid of side length $S$. For each $\mathbf{p}\in\Omega$, the Canonical Query Bank contains a learnable embedding $\mathbf{e}_{\mathbf{p}}\in\mathbb{R}^{d}$. We add a learned linear projection of the normalized grid coordinate $\bar{\mathbf{p}}\in[-1,1]^3$:
\begin{equation}
  \mathbf{q}_{\mathbf{p}}
  = \mathbf{e}_{\mathbf{p}} + \phi(\bar{\mathbf{p}}),
  \qquad \mathbf{Q}=[\mathbf{q}_{\mathbf{p}}]_{\mathbf{p}\in\Omega}.
  \label{eq:canonical-query-bank}
\end{equation}
The same bank $\mathbf{Q}\in\mathbb{R}^{S^3\times d}$ is used for all views.

Let $\mathbf{X}_v\in\mathbb{R}^{P\times d}$ be the projected and normalized patch tokens extracted from image $I_v$, where $P$ is the number of patches and $d$ is the feature width. The same query bank reads each image independently (Fig.~\ref{fig:canvex-spatial-fusion}). For view $v$, the patch tokens supply the keys and values, and the attention update is added to the initial queries:
\begin{equation}
  \mathbf{E}_v
  = \mathbf{Q} +
  \operatorname{MHA}_{\mathrm{img}}\!
  \left(\operatorname{LN}(\mathbf{Q}),\mathbf{X}_v,\mathbf{X}_v\right),
  \label{eq:per-view-evidence}
\end{equation}
where the arguments of $\operatorname{MHA}$ are queries, keys, and values, respectively. The residual carries the shared query embedding at each location, and the attention update depends on the evidence available in view $v$. The result is a tensor $\mathbf{E}\in\mathbb{R}^{V\times S\times S\times S\times d}$, with the batch dimension omitted. The shared query index provides a learned spatial association for features from different views, whose correspondence to image regions is examined in Section~\ref{sec:analysis-grounding}.

\subsubsection{Cross-View Interaction in 3D Windows}

We partition the canonical grid into nonoverlapping cubic windows of side length $w$ and apply the same partition to every view. For each spatial window $\mathcal{W}$, we flatten the $w^3$ spatial features of each view into a sequence and concatenate the sequences across views along the token dimension:
\begin{equation}
  \mathbf{T}_{\mathcal{W}}
  = [\mathbf{E}_{v,\mathbf{p}}]_{v=1,\ldots,V;\,\mathbf{p}\in\mathcal{W}}
  \in\mathbb{R}^{Vw^3\times d}.
  \label{eq:window-tokens}
\end{equation}
For a batch of $B$ objects, we arrange the features as $B\times N\times (Vw^3)\times d$, where $N=(S/w)^3$ is the number of windows per object. The first two axes index $BN$ independent sequences. Fig.~\ref{fig:canvex-spatial-fusion} follows one such sequence in each pass. Attention spans all views and all cells within the selected window. The same pre-normalized Transformer block processes every sequence,
\begin{equation}
  \begin{aligned}
    \mathbf{U}                & = \mathbf{T}_{\mathcal{W}}+
    \operatorname{SA}_{\mathcal{M}}
    \bigl(\operatorname{LN}(\mathbf{T}_{\mathcal{W}})\bigr), \\
    \mathbf{T}'_{\mathcal{W}} & = \mathbf{U}+
    \operatorname{FFN}\bigl(\operatorname{LN}(\mathbf{U})\bigr),
  \end{aligned}
  \label{eq:window-block}
\end{equation}
where $\operatorname{SA}_{\mathcal{M}}$ denotes multi-head self-attention with mask $\mathcal{M}$ and the feed-forward network acts independently on each token. The first block uses unrestricted attention within each window. A token can attend to evidence at the same or neighboring spatial locations from any view in its window. The updated tokens are restored to their original view and spatial indices.

Following Swin Transformer~\cite{liu2021swin}, we cyclically shift the grid along all three axes before the second block to connect adjacent windows. An attention mask excludes pairs brought together solely by cyclic wraparound. After attention, we reverse the shift to restore the canonical grid. This regrouping lets adjacent locations exchange evidence across the previous partition while retaining a separate feature for every view and location. The window attention score computation scales as $O(S^3 V^2 w^3 d)$ per block, compared with $O(S^6 V^2 d)$ for attention over the entire view--space tensor.

\begin{figure}[t]
  \centering
  \includegraphics[width=\columnwidth]{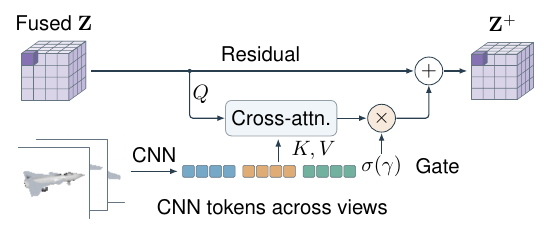}
  \caption{CNN detail retrieval. Each fused query attends to one sequence of CNN tokens from all views. The gate scales the retrieved detail before it is added to the original query.}
  \label{fig:canvex-detail-retrieval}
\end{figure}

\subsubsection{View Consensus}

After local cross-view interaction, we aggregate the updated evidence $\widetilde{\mathbf{E}}$ independently at each canonical location. We prepend the corresponding query from~\eqref{eq:canonical-query-bank} to the $V$ view tokens and apply a Transformer block along the resulting sequence:
\begin{equation}
  \mathbf{z}_{\mathbf{p}} =
  \left[\mathcal{B}_{\mathrm{view}}\!
    \left([\mathbf{q}_{\mathbf{p}},
      \widetilde{\mathbf{E}}_{1,\mathbf{p}},\ldots,
      \widetilde{\mathbf{E}}_{V,\mathbf{p}}]\right)\right]_{0}.
  \label{eq:view-consensus}
\end{equation}
The subscript $0$ selects the updated query token. Retaining this token yields one fused feature per location. Spatial exchange has already taken place in the preceding window blocks, so this step operates only on the tokens associated with the same location.

\subsection{CNN Detail Retrieval}

The fused grid provides a spatial index for retrieving local image details. Inspired by the convolutional features used in Pix2Vox~\cite{9009507}, we use each fused feature as a query to retrieve cues such as object boundaries from the input views.

A shared CNN extracts a spatial feature map from each image. We flatten these maps and concatenate them into a single token sequence $\mathbf{C}$ across views. Each fused query attends to that sequence, with the softmax taken over the full set of CNN tokens. The two paths in Fig.~\ref{fig:canvex-detail-retrieval} meet at a residual addition. The fused grid provides the identity path, and the retrieved features enter through a learned gate:
\begin{equation}
  \mathbf{Z}^{+}
  = \mathbf{Z}+\sigma(\gamma)\,
  \operatorname{MHA}_{\mathrm{detail}}(\mathbf{Z},\mathbf{C},\mathbf{C}),
  \label{eq:cnn-detail-retrieval}
\end{equation}
where $\mathbf{Z}=[\mathbf{z}_{\mathbf{p}}]_{\mathbf{p}\in\Omega}$, $\sigma$ is the sigmoid function, and $\gamma$ is a learned scalar initialized to give the detail branch a small contribution. The attention uses separate linear projections for queries, keys, and values. Queries and keys are normalized before projection. This retrieval is performed on the latent representation before voxel decoding.

We retrieve CNN details on the fused $8^3$ grid, where each query represents a coarse 3D region before upsampling. Attaching the branch at $16^3$ or $32^3$ would increase the query count from 512 to 4,096 or 32,768, substantially increasing attention cost.

\subsection{Voxel Decoder}
\label{sec:spatial-decoder-interface}

\begin{figure}[t]
  \centering
  \includegraphics[width=\columnwidth]{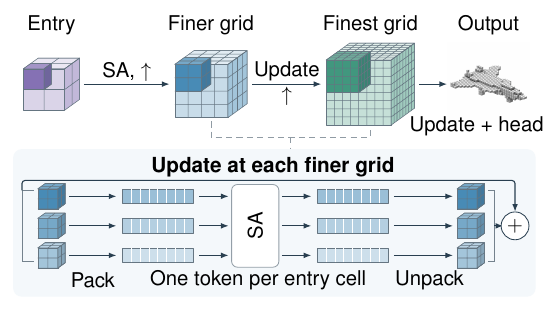}
  \caption{Progressive voxel decoding. Each upsampling step ($\uparrow$) doubles the grid side length. The highlighted cell spans $2^3$ and then $4^3$ finer locations. The inset illustrates the first update for three entry cells. Each cell contributes one packed token to self-attention (SA) across cells. The unpacked features are added to the upsampled grid.}
  \label{fig:canvex-voxel-decoder}
\end{figure}

We normalize the enriched queries $\mathbf{Z}^{+}$ and apply a shared linear projection to match the input width of the progressive LRGT decoder~\cite{Long-Range-Group-trans} at the corresponding spatial resolution. Fig.~\ref{fig:canvex-voxel-decoder} illustrates entry-grid self-attention followed by successive 3D transposed convolutions. At finer resolutions, the decoder packs features within each entry-grid cell into one token, so self-attention uses the same spatial indices while processing features at the current resolution. The updated tokens are unpacked and added to the upsampled features. A pointwise occupancy head with sigmoid activation produces voxel probabilities.

For a fixed number of latent values, a finer grid leaves fewer channels per location. We study this trade-off with known occupancy grids in Section~\ref{sec:decoder-interface-study} and with RGB inputs in Section~\ref{sec:analysis-resolution}.

\subsection{Training Objective}

We supervise the final occupancy predictions with the Dice-style overlap objective implemented in LRGT~\cite{Long-Range-Group-trans}. Let $\widehat{y}_j$ and $y_j$ denote the predicted probability and binary target at output voxel $j$. For each object, the loss is
\begin{equation}
  \mathcal{L}_{\mathrm{vox}}
  = 1-\frac{\sum_j \widehat{y}_j y_j+1}
  {\sum_j (\widehat{y}_j^2+y_j^2)+1}.
  \label{eq:voxel-dice-loss}
\end{equation}
We retain the original loss normalization and unit smoothing of LRGT and average the loss over objects in a training batch.

\section{Reconstruction Experiments}

\subsection{ShapeNet Data and Evaluation Protocol}
\noindent\textbf{Training and evaluation data.}
We train and evaluate 3DFI on the standard 13-category ShapeNet~\cite{chang2015shapenet} benchmark used by Pix2Vox++~\cite{xie_pix2vox_2020} and LRGT~\cite{Long-Range-Group-trans}. The splits contain 30,643 training, 4,371 validation, and 8,770 test objects, each with up to 24 views and a canonical $32^3$ occupancy grid. We follow LRGT for view sampling, cropping, resizing, and background compositing. We apply a $128\times128$ center crop and $224\times224$ resize throughout. Training uses randomly sampled views without replacement and a shared background color per object (225--255 per channel). Validation and testing use the first $V$ indexed views and a fixed gray background (240 per channel). We test at $V\in\{1,2,3,4,5,8,12,16,20\}$.

\noindent\textbf{Evaluation metrics.}
For voxel reconstruction, we classify a voxel as occupied at a predicted probability threshold of 0.4. For test object $i$, let $\widehat{\mathcal{O}}_i$ and $\mathcal{O}_i$ denote the predicted and ground-truth occupied voxel sets. We report the object-wise mean intersection over union,
\begin{equation}
  \mathrm{IoU}
  = \frac{1}{N}\sum_{i=1}^{N}
  \frac{|\widehat{\mathcal{O}}_i\cap\mathcal{O}_i|}
  {|\widehat{\mathcal{O}}_i\cup\mathcal{O}_i|},
  \label{eq:eval-iou}
\end{equation}
where $N$ is the number of test objects. For the surface F-score, we extract meshes from the predicted and ground-truth occupancy grids using marching cubes and sample 8,192 points uniformly by surface area from each mesh. We compute precision and recall by nearest neighbor matching within a distance of 1\% of the canonical grid side length. We take their harmonic mean per object and average over the test set.

\begin{figure}[t]
  \centering
  \includegraphics[width=\columnwidth]{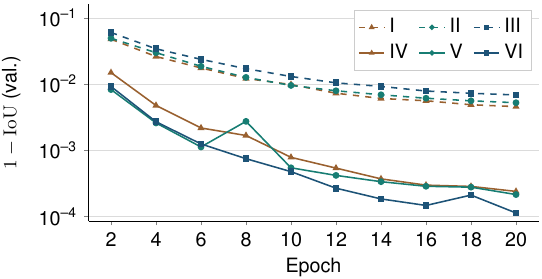}
  \caption{Voxel autoencoder validation error on a logarithmic scale. Dashed lines show $4^3$ grids (I--III) and solid lines show $8^3$ grids (IV--VI). Curves of the same color share the same latent budget.}
  \label{fig:voxel-ae-iou}
\end{figure}

\subsection{Selecting the Voxel Decoder Interface}
\label{sec:decoder-interface-study}

To choose the decoder input independently of image encoding, we first reconstruct ground-truth occupancy grids with a voxel autoencoder (AE). The AE uses an LRGT-style decoder without encoder-to-decoder skip connections and $32^3$ ShapeNet targets. In Fig.~\ref{fig:voxel-ae-iou}, variants I--III use a $4^3$ grid with 512, 768, and 1,024 channels, respectively. Variants IV--VI use an $8^3$ grid with 64, 96, and 128 channels. Corresponding widths match the number of latent values per object, giving three budgets of 32,768, 49,152, and 65,536 values. We train each configuration for 20 epochs and measure mean validation IoU at an occupancy threshold of 0.5. The autoencoder decoders have 1.733--1.782 million trainable parameters for the $4^3$ grids and 1.616--1.622 million for the $8^3$ grids.

At each matched latent budget, the $8^3$ configuration achieves higher final validation IoU than the corresponding $4^3$ configuration. Within the $8^3$ configurations, variant V reaches 0.99171 after two epochs and finishes at 0.99979 with 96 channels and 1.619 million trainable decoder parameters. Increasing the width to 128 channels in variant VI increases the number of latent values by one-third and improves final IoU by 0.00010. Given this small gain in voxel autoencoding, we use 96 channels at the $8^3$ decoder input for RGB reconstruction.

\begin{figure*}[t]
  \centering
  \includegraphics[width=.95\textwidth]{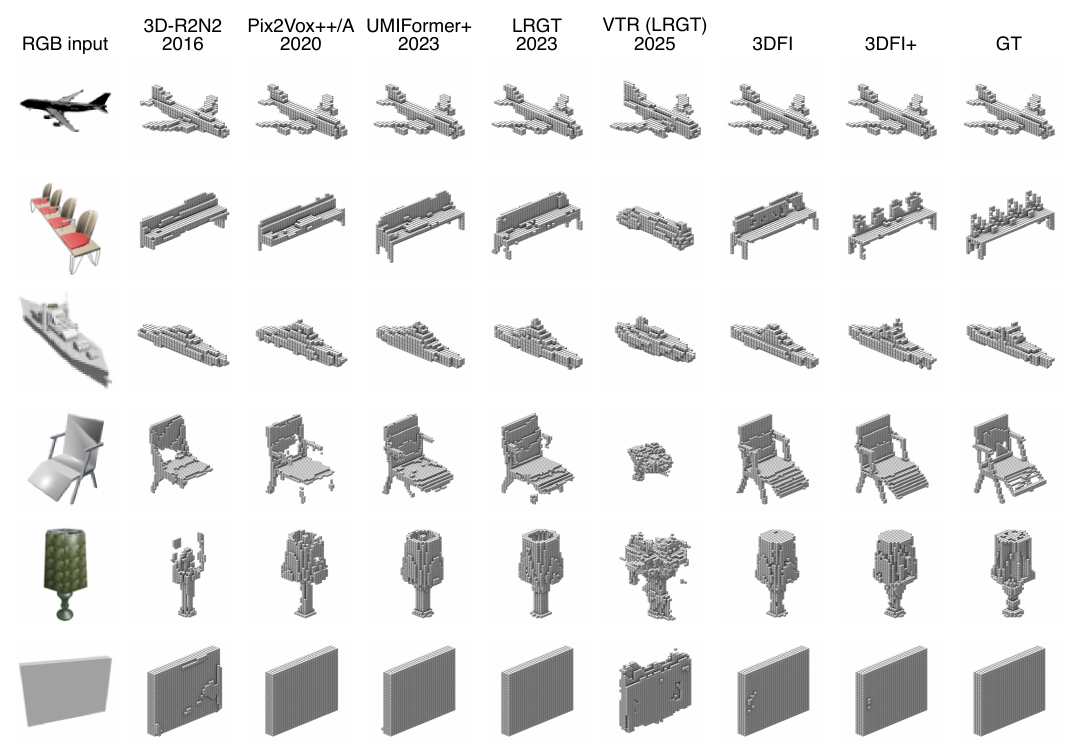}
  \caption{Qualitative comparison on six ShapeNet test objects reconstructed from eight views. Each row shows the first RGB input and voxel renders at a common viewpoint and scale.}
  \label{fig:shapenet-qualitative-comparison}
\end{figure*}

\newcommand{\viewSelectionDisplayNote}{}
\renewcommand{\viewSelectionDisplayNote}{The original $32^3$ grids are shown. }

\begin{figure}[t]
  \centering
  \includegraphics[width=\columnwidth]{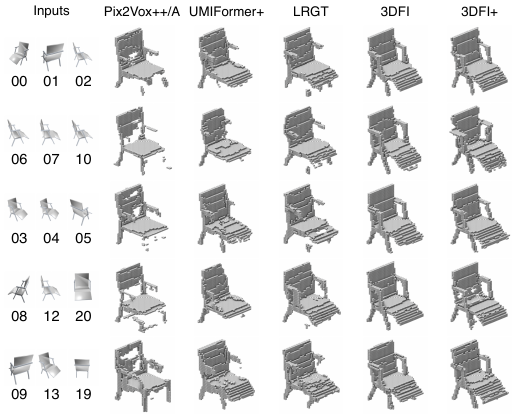}
  \caption{View selection on a ShapeNet chair from five three-view sets. Input rendering indices are shown. \viewSelectionDisplayNote Predictions share a viewpoint and scale.}
  \label{fig:shapenet-view-selection}
\end{figure}

\subsection{Implementation and Training Settings}
We use 3DFI and 3DFI+ to denote the same reconstruction architecture trained with three and eight views per object, respectively. Both models accept a variable number of views at test time.
Unless otherwise specified, 3DFI and 3DFI+ use a shared DINOv2~\cite{oquab2023dinov2} ViT-B/14 backbone to extract patch tokens from $224\times224$ images. For DINOv2, we convert the images to RGB and apply ImageNet normalization. The query grid has side length $S=8$ and feature width $d=768$. 3DFI uses $2^3$ windows and a one-cell offset along each axis in the shifted block. The per-view read, local cross-view interaction, and view consensus use 12 attention heads. Query embeddings are initialized from a zero-mean normal distribution with a standard deviation of 0.02. The component and view-count studies also use DeiT-B/16~\cite{touvron2021deit}.

The detail branch uses ResNet-34~\cite{he2016resnet} through its third residual stage, yielding 256 channels per token. The detail read uses eight attention heads and its gate logit is initialized to $-2$.

We train for 200 epochs with AdamW~\cite{loshchilov2019adamw} and a global batch size of 64 objects. The initial learning rates are $2\times10^{-5}$ for the image encoder and $2\times10^{-4}$ for the remaining modules. We reduce both rates by a factor of ten after epochs 109 and 164. Training the three-view model takes 6.194 hours on four NVIDIA H100 GPUs.

\subsection{ShapeNet Comparison}
\subsubsection{Qualitative Comparison}
For each of six randomly sampled objects from distinct categories, we give all models the same eight views and use the released checkpoints and inference pipelines for the baselines (Fig.~\ref{fig:shapenet-qualitative-comparison}). Both 3DFI models preserve the wing and fuselage contours in the first row. In the second row, only 3DFI+ separates the individual seat backs. The fourth row illustrates a limitation of voxel evaluation. The seat contour predicted by 3DFI+ follows the RGB silhouette more closely than the voxel reference does, possibly because voxelization removes fine details.

\begin{table*}[t]
  \centering
  \caption{ShapeNet reconstruction across test view counts. Each cell reports IoU / F-score at 1\% ($\uparrow$).}
  \label{tab:shapenet-main}
  \scriptsize
  \setlength{\tabcolsep}{1.3pt}
  \renewcommand{\arraystretch}{1.12}
  \begin{tabularx}{\textwidth}{c!{\color{black!28}\vrule width .35pt}l*{9}{>{\centering\arraybackslash}X}}
    \noalign{\hrule height .8pt}
    \textbf{Year}                               & \textbf{Method}                                                             & \textbf{1 view}                           & \textbf{2 views}                          & \textbf{3 views}                          & \textbf{4 views}                          & \textbf{5 views}                          & \textbf{8 views}                          & \textbf{12 views}                         & \textbf{16 views}                         & \textbf{20 views}                         \\
    \hline
    2016                                        & 3D-R2N2~\cite{3Dr2n2}                                                       & 0.560 / 0.351                             & 0.603 / 0.368                             & 0.617 / 0.372                             & 0.625 / 0.378                             & 0.634 / 0.382                             & 0.635 / 0.383                             & 0.636 / 0.382                             & 0.636 / 0.382                             & 0.636 / 0.383                             \\
    \rowcolor{black!3.5} 2019                   & AttSets~\cite{Yang_2019-attention1}                                         & 0.642 / 0.395                             & 0.662 / 0.418                             & 0.670 / 0.426                             & 0.675 / 0.430                             & 0.677 / 0.432                             & 0.685 / 0.444                             & 0.688 / 0.445                             & 0.692 / 0.447                             & 0.693 / 0.448                             \\
    2020                                        & Pix2Vox++~\cite{xie_pix2vox_2020}                                           & 0.670 / 0.436                             & 0.695 / 0.452                             & 0.704 / 0.455                             & 0.708 / 0.457                             & 0.711 / 0.458                             & 0.715 / 0.459                             & 0.717 / 0.460                             & 0.718 / 0.461                             & 0.719 / 0.462                             \\
    \rowcolor{black!3.5}                        & EVolT~\cite{EVOLT}                                                          & \textemdash / \textemdash                 & \textemdash / \textemdash                 & \textemdash / \textemdash                 & 0.609 / 0.358                             & \textemdash / \textemdash                 & 0.698 / 0.448                             & 0.720 / 0.475                             & 0.729 / 0.486                             & 0.735 / 0.492                             \\
    \rowcolor{black!3.5} \multirow{-2}{*}{2021} & 3D-RETR~\cite{3d-retr}                                                      & 0.674 / \textemdash                       & 0.707 / \textemdash                       & 0.716 / \textemdash                       & 0.720 / \textemdash                       & 0.723 / \textemdash                       & 0.727 / \textemdash                       & 0.729 / \textemdash                       & 0.730 / \textemdash                       & 0.731 / \textemdash                       \\
    2022                                        & LegoFormer~\cite{yagubbayli2022legoformertransformersblockbyblockmultiview} & 0.519 / 0.282                             & 0.644 / 0.392                             & 0.679 / 0.428                             & 0.694 / 0.444                             & 0.703 / 0.453                             & 0.713 / 0.464                             & 0.717 / 0.470                             & 0.719 / 0.472                             & 0.721 / 0.472                             \\
    \rowcolor{black!3.5}                        & GARNet~\cite{zhu_garnet_2023}                                               & 0.673 / 0.418                             & 0.705 / 0.455                             & 0.716 / 0.468                             & 0.722 / 0.475                             & 0.726 / 0.479                             & 0.731 / 0.486                             & 0.734 / 0.489                             & 0.736 / 0.491                             & 0.737 / 0.492                             \\
    \rowcolor{black!3.5}                        & GARNet+~\cite{zhu_garnet_2023}                                              & 0.655 / 0.399                             & 0.696 / 0.446                             & 0.712 / 0.465                             & 0.719 / 0.475                             & 0.725 / 0.481                             & 0.733 / 0.491                             & 0.737 / 0.498                             & 0.740 / 0.501                             & 0.742 / 0.504                             \\
    \rowcolor{black!3.5}                        & UMIFormer~\cite{10378126}                                                   & 0.6802 / 0.4281                           & 0.7384 / 0.4919                           & 0.7518 / 0.5067                           & 0.7573 / 0.5127                           & 0.7612 / 0.5168                           & 0.7661 / 0.5213                           & 0.7682 / 0.5232                           & 0.7696 / 0.5245                           & 0.7702 / 0.5251                           \\
    \rowcolor{black!3.5}                        & UMIFormer++~\cite{10378126}                                                 & 0.5672 / 0.3177                           & 0.7115 / 0.4568                           & 0.7447 / 0.4947                           & 0.7588 / 0.5104                           & 0.7681 / 0.5216                           & 0.7790 / 0.5348                           & 0.7843 / 0.5415                           & 0.7873 / 0.5451                           & 0.7886 / 0.5466                           \\
    \rowcolor{black!3.5}                        & LRGT~\cite{Long-Range-Group-trans}                                          & 0.6962 / 0.4461                           & 0.7462 / 0.5005                           & 0.7590 / 0.5148                           & 0.7653 / 0.5214                           & 0.7692 / 0.5257                           & 0.7744 / 0.5311                           & 0.7766 / 0.5337                           & 0.7781 / 0.5347                           & 0.7786 / 0.5353                           \\
    \rowcolor{black!3.5} \multirow{-6}{*}{2023} & LRGT++~\cite{Long-Range-Group-trans}                                        & 0.5847 / 0.3378                           & 0.7145 / 0.4618                           & 0.7476 / 0.4989                           & 0.7625 / 0.5161                           & 0.7719 / 0.5271                           & 0.7833 / 0.5403                           & 0.7888 / 0.5467                           & 0.7912 / 0.5497                           & 0.7922 / 0.5510                           \\
                                                & MA-R~\cite{lee2024mar}                                                      & 0.636 / 0.360                             & 0.681 / 0.414                             & 0.699 / 0.438                             & 0.708 / 0.450                             & 0.713 / 0.458                             & 0.721 / 0.470                             & 0.726 / 0.477                             & 0.729 / 0.480                             & 0.730 / 0.483                             \\
                                                & VIPNet~\cite{ye2024vipnet}                                                  & 0.676 / 0.421                             & 0.714 / 0.464                             & 0.727 / 0.479                             & \textemdash / \textemdash                 & 0.737 / 0.491                             & 0.742 / 0.498                             & 0.745 / 0.502                             & \textemdash / \textemdash                 & 0.747 / 0.505                             \\
    \multirow{-3}{*}{2024}                      & VIPNet+~\cite{ye2024vipnet}                                                 & 0.669 / 0.409                             & 0.713 / 0.460                             & 0.729 / 0.480                             & \textemdash / \textemdash                 & 0.742 / 0.496                             & 0.750 / 0.506                             & 0.754 / 0.512                             & \textemdash / \textemdash                 & 0.757 / 0.516                             \\
    \rowcolor{black!3.5}                        & CVT~\cite{Shi2025}                                                          & 0.7000 / 0.449                            & 0.750 / 0.505                             & 0.764 / 0.520                             & 0.770 / 0.527                             & 0.774 / 0.531                             & 0.778 / 0.534                             & 0.779 / 0.535                             & 0.780 / 0.535                             & 0.780 / 0.535                             \\
    \rowcolor{black!3.5}                        & MEGNet~\cite{shi2025megnet}                                                 & 0.680 / \textemdash                       & 0.708 / \textemdash                       & 0.719 / \textemdash                       & 0.724 / \textemdash                       & 0.727 / \textemdash                       & 0.731 / \textemdash                       & 0.734 / \textemdash                       & 0.736 / \textemdash                       & 0.736 / \textemdash                       \\
    \rowcolor{black!3.5}                        & WGA-SWIN~\cite{wga-swin} & 0.7032 / 0.4596 & 0.7487 / 0.5095 & 0.7636 / 0.5261 & 0.7732 / 0.5312 & 0.7748 / 0.5354 & 0.7786 / 0.5408 & 0.7808 / 0.5427 & 0.7819 / 0.5442 & 0.7827 / 0.5457 \\
    \rowcolor{black!3.5} \multirow{-4}{*}{2025} & WGA-SWIN+~\cite{wga-swin} & 0.5976 / 0.3492 & 0.7217 / 0.4723 & 0.7563 / 0.5109 & 0.7712 / 0.5297 & 0.7814 / 0.5379 & 0.7882 / 0.5492 & 0.7955 / 0.5565 & 0.7996 / 0.5594 & 0.8017 / 0.5617 \\
                                                & M3RCS (3)~\cite{li2026m3rcs}                                                & 0.7026 / 0.4501                           & 0.7544 / 0.5071                           & 0.7688 / 0.5228                           & 0.7752 / 0.5299                           & 0.7791 / 0.5338                           & 0.7828 / 0.5371                           & 0.7850 / 0.5389                           & 0.7859 / 0.5396                           & 0.7879 / 0.5406                           \\
    \multirow{-2}{*}{2026}                      & M3RCS++ (8)~\cite{li2026m3rcs}                                              & 0.5852 / 0.3381                           & 0.7178 / 0.4662                           & 0.7545 / 0.5075                           & 0.7695 / 0.5244                           & 0.7796 / 0.5363                           & 0.7921 / 0.5409                           & 0.7981 / 0.5480                           & 0.8008 / 0.5512                           & 0.8026 / 0.5533                           \\
    \hline
    \rowcolor{black!6}                          & \textbf{3DFI} & \textbf{0.7429} / \textbf{0.4813} & \textbf{0.7851} / \textbf{0.5248} & \textbf{0.7989} / \textbf{0.5399} & \textbf{0.8048} / \textbf{0.5464} & 0.8092 / \textbf{0.5511} & 0.8142 / 0.5563 & 0.8164 / 0.5587 & 0.8175 / 0.5596 & 0.8176 / 0.5597 \\
    \rowcolor{black!6}                          & \textbf{3DFI+}                                                              & 0.6641 / 0.3982                           & 0.7581 / 0.4940                           & 0.7876 / 0.5264                           & 0.8007 / 0.5406 & \textbf{0.8101} / 0.5510 & \textbf{0.8220} / \textbf{0.5643} & \textbf{0.8280} / \textbf{0.5713} & \textbf{0.8311} / \textbf{0.5749} & \textbf{0.8321} / \textbf{0.5762} \\
    \noalign{\hrule height .8pt}
  \end{tabularx}
  \tablenote{Bold marks the highest reported value for each metric and view count. A dash indicates an unreported value. WGA-SWIN and WGA-SWIN+ use occupancy thresholds of 0.5 and 0.4, respectively.}
\end{table*}

\begin{table*}[t]
  \centering
  \caption{Reconstruction results from a single view on 13 ShapeNet categories measured by IoU ($\uparrow$).}
  \label{tab:shapenet-category}
  \footnotesize
  \setlength{\tabcolsep}{3pt}
  \renewcommand{\arraystretch}{1.04}
  \begin{tabular*}{\textwidth}{@{\extracolsep{\fill}}c|*{9}{c}@{}}
    \noalign{\hrule height .8pt}
    \textbf{Category} & \textbf{3D-R2N2}~\cite{3Dr2n2} & \textbf{AttSets}~\cite{Yang_2019-attention1} & \textbf{Pix2Vox++}~\cite{xie_pix2vox_2020} & \textbf{3D-RETR}~\cite{3d-retr} & \textbf{LRGT}~\cite{Long-Range-Group-trans} & \textbf{MEGNet}~\cite{shi2025megnet} & \textbf{M3RCS}~\cite{li2026m3rcs} & \textbf{3DFI} & \textbf{3DFI+} \\
    \hline
    \textbf{cabinet} & 0.716 & 0.783 & 0.799 & 0.804 & 0.8074 & 0.789 & 0.8082 & \textbf{0.8374} & 0.7474 \\
    \textbf{car} & 0.798 & 0.844 & 0.858 & 0.858 & 0.8582 & 0.858 & 0.8589 & \textbf{0.8764} & 0.8218 \\
    \textbf{airplane} & 0.513 & 0.594 & 0.674 & 0.696 & 0.6980 & 0.708 & 0.7020 & \textbf{0.7458} & 0.6642 \\
    \textbf{bench} & 0.421 & 0.552 & 0.608 & 0.643 & 0.6435 & 0.632 & 0.6430 & \textbf{0.7125} & 0.5743 \\
    \textbf{display} & 0.468 & 0.565 & 0.548 & 0.576 & 0.6074 & 0.560 & 0.6163 & \textbf{0.6755} & 0.5791 \\
    \textbf{lamp} & 0.381 & 0.445 & 0.457 & 0.463 & 0.5217 & 0.473 & 0.5379 & \textbf{0.5770} & 0.5373 \\
    \textbf{chair} & 0.466 & 0.559 & 0.581 & 0.579 & 0.6059 & \textbf{0.854} & 0.6121 & 0.6672 & 0.5790 \\
    \textbf{table} & 0.513 & 0.590 & 0.620 & 0.615 & 0.6557 & 0.630 & 0.6694 & \textbf{0.7092} & 0.6329 \\
    \textbf{speaker} & 0.662 & 0.721 & 0.617 & 0.719 & 0.7367 & 0.720 & 0.7602 & \textbf{0.7978} & 0.7353 \\
    \textbf{rifle} & 0.544 & 0.601 & \textbf{0.721} & 0.665 & 0.6737 & 0.649 & 0.6871 & 0.7152 & 0.6412 \\
    \textbf{sofa} & 0.628 & 0.703 & 0.725 & 0.729 & 0.7321 & 0.722 & 0.7373 & \textbf{0.7841} & 0.6888 \\
    \textbf{telephone} & 0.661 & 0.743 & 0.809 & 0.796 & 0.8088 & 0.817 & 0.8079 & \textbf{0.8331} & 0.6966 \\
    \textbf{watercraft} & 0.513 & 0.601 & 0.603 & 0.621 & 0.6435 & 0.616 & 0.6437 & \textbf{0.6925} & 0.6162 \\
    \hline
    \textbf{Overall} & 0.560 & 0.642 & 0.670 & 0.674 & 0.6958 & 0.680 & 0.7026 & \textbf{0.7429} & 0.6641 \\
    \noalign{\hrule height .8pt}
  \end{tabular*}
  \tablenote{Bold marks the highest IoU in each row.}
\end{table*}

\subsubsection{Reconstruction Across View Counts}
Table~\ref{tab:shapenet-main} compares object-level IoU and surface F-score from our fixed-view evaluations with the reported baseline results. The two training regimes favor different input sizes. The three-view model leads on both metrics for one to four views, whereas the eight-view model leads on both for eight or more. At five views, 3DFI+ has the higher IoU and 3DFI the higher F-score.
The single-view breakdown in Table~\ref{tab:shapenet-category} shows that 3DFI leads in 11 of 13 categories.

WGA-SWIN+~\cite{wga-swin} and M3RCS++~\cite{li2026m3rcs} achieve 0.8017 and 0.8026 IoU with 20 views, respectively. With four views, 3DFI surpasses both, reaching 0.8048. At 20 views, 3DFI+ exceeds the strongest baseline by 2.95 percentage points. These gains reflect the complete reconstruction architecture. Section~\ref{sec:analysis-interaction} examines the interaction design through controlled comparisons.

\subsubsection{Sensitivity to View Selection}
To assess sensitivity to view selection at a fixed input budget, we sample 20 distinct three-view combinations for each of the 8,770 test objects and evaluate all checkpoints on the same combinations. 3DFI leads in mean IoU in every round. Table~\ref{tab:view-selection-stability} shows that 3DFI and LRGT exhibit nearly identical mean per-object ranges and standard deviations, with 3DFI achieving the smallest range and LRGT the smallest standard deviation. UMIFormer+ is considerably more sensitive to view selection, with a mean per-object IoU range of 19.87 percentage points and a standard deviation of 5.30 points.

A stable test-set average can conceal large differences for individual objects. For 3DFI, the test-set mean spans just 0.18 percentage points across rounds, yet the best and worst combinations for a given object differ by 12.59 points on average. Fig.~\ref{fig:shapenet-view-selection} illustrates this sensitivity even for LRGT, which recovers the chair legs from some combinations but misses parts of them from others. We omit VTR (LRGT) from Fig.~\ref{fig:shapenet-view-selection} because it fails to recover the chair's main structure across the five sets. Its quantitative results are included in Table~\ref{tab:view-selection-stability}.

\begin{table}[t]
  \centering
  \caption{Sensitivity to test-view selection on ShapeNet with three input views.}
  \label{tab:view-selection-stability}
  \footnotesize
  \setlength{\tabcolsep}{3pt}
  \begin{tabular*}{\columnwidth}{@{\extracolsep{\fill}}lccc@{}}
    \noalign{\hrule height .8pt}
    \textbf{Method} & \textbf{IoU} $\uparrow$ & \textbf{Std.} $\downarrow$ & \textbf{Range} $\downarrow$ \\
    \hline
    3D-R2N2~\cite{3Dr2n2} & 0.6482 & 0.0440 & 0.1598 \\
    Pix2Vox++/A~\cite{xie_pix2vox_2020} & 0.7029 & 0.0357 & 0.1286 \\
    UMIFormer+~\cite{10378126} & 0.7434 & 0.0530 & 0.1987 \\
    LRGT~\cite{Long-Range-Group-trans} & 0.7584 & \textbf{0.0345} & 0.1260 \\
    VTR (LRGT)~\cite{zhang2025projections} & 0.3800 & 0.0575 & 0.2110 \\
    \hline
    3DFI & \textbf{0.7971} & 0.0348 & \textbf{0.1259} \\
    \noalign{\hrule height .8pt}
  \end{tabular*}
  \tablenote{IoU is the mean over objects and draws. Standard deviation and range are computed across draws for each object and then averaged over objects. The best value in each column is shown in bold.}
\end{table}

\begin{table}[t]
  \centering
  \caption{Direct transfer to single-view voxel reconstruction on 2,894 Pix3D chair images.}
  \label{tab:pix3d-iou}
  \footnotesize
  \setlength{\tabcolsep}{3pt}
  \begin{tabular*}{\columnwidth}{@{\extracolsep{\fill}}lrr@{}}
    \noalign{\hrule height .8pt}
    \textbf{Method} & \textbf{Mean IoU} $\uparrow$ & \textbf{F-score@1\%} $\uparrow$ \\
    \hline
    3D-R2N2~\cite{3Dr2n2} & 0.1746 & 0.1238 \\
    Pix2Vox++/A~\cite{xie_pix2vox_2020} & 0.1319 & 0.1214 \\
    UMIFormer+~\cite{10378126} & 0.1493 & 0.1177 \\
    LRGT~\cite{Long-Range-Group-trans} & 0.1723 & 0.1335 \\
    VTR (LRGT)~\cite{zhang2025projections} & 0.1322 & 0.0985 \\
    \hline
    3DFI & \textbf{0.1965} & \textbf{0.1505} \\
    \noalign{\hrule height .8pt}
  \end{tabular*}
  \tablenote{All methods use the annotated foreground masks and an occupancy threshold of 0.4. The best value in each column is shown in bold.}
\end{table}

\begin{figure}[t]
    \centering
    \includegraphics[width=\columnwidth]{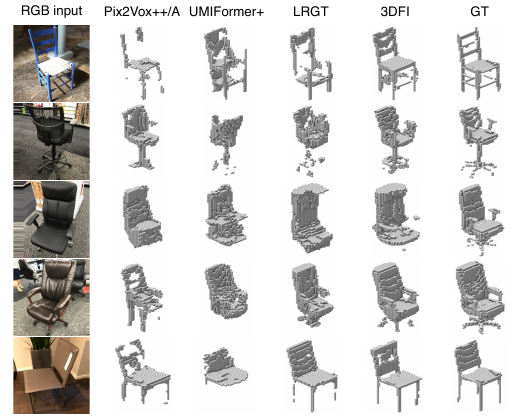}
    \caption{Single-view Pix3D reconstruction with annotated foreground masks. The first column shows the original RGB crops. The remaining columns show reconstructions from masked inputs and the voxel ground truth. The 3DFI column uses the checkpoint trained with three views.}
    \label{fig:pix3d-masked-reconstruction}
  \end{figure}

\subsection{Direct Transfer to Real Images on Pix3D}
\label{sec:pix3d}

We evaluate direct transfer from synthetic renderings to real photographs on all 2,894 untruncated and unoccluded chair images in the Pix3D~\cite{sun2018pix3d} subset used by Pix2Vox++~\cite{xie_pix2vox_2020}. Each model receives one image cropped around the annotated bounding box, with pixels outside the provided foreground mask set to a constant gray. To isolate transfer from ShapeNet, we evaluate all models at the same occupancy threshold without Pix3D-specific fine-tuning. We use the publicly released baseline checkpoints and the 3DFI checkpoint trained with three views. This protocol differs from the evaluation reported for LRGT~\cite{Long-Range-Group-trans}, which used models trained on ShapeNet chair renderings with randomized SUN backgrounds. We therefore evaluate the released three-view LRGT checkpoint on the same masked images as the other models.

Compared with the strongest baselines for IoU (3D-R2N2) and F-score (LRGT), 3DFI gains 2.19 and 1.70 percentage points, respectively (Table~\ref{tab:pix3d-iou}).

Fig.~\ref{fig:pix3d-masked-reconstruction} shows that 3DFI recovers the seat and backrest in several examples, though thin supports and strongly foreshortened chairs remain difficult.

\begin{table}[t]
  \centering
  \caption{Point-cloud reconstruction on the 22-scene DTU test split at $2\times$ downsampling and full ($1\times$) resolution (mm).}
  \label{tab:dtu-transfer}
  \footnotesize
  \setlength{\tabcolsep}{2.2pt}
  \begin{tabular*}{\columnwidth}{@{\extracolsep{\fill}}lcccccc@{}}
    \toprule
    & \multicolumn{3}{c}{$2\times$ downsampling} & \multicolumn{3}{c}{$1\times$ full resolution} \\
    \cmidrule(lr){2-4}\cmidrule(lr){5-7}
    \textbf{Metric} & \textbf{Baseline} & \textbf{3DFI} & \textbf{Rel.} & \textbf{Baseline} & \textbf{3DFI} & \textbf{Rel.} \\
    \midrule
    Acc. & \textbf{0.5356} & 0.5427 & $+1.33\%$ & \textbf{0.3472} & 0.3833 & $+10.42\%$ \\
    Comp. & 0.5160 & \textbf{0.4781} & $-7.35\%$ & 0.4595 & \textbf{0.3825} & $-16.76\%$ \\
    Overall & 0.5258 & \textbf{0.5104} & $-2.93\%$ & 0.4034 & \textbf{0.3829} & $-5.06\%$ \\
    \bottomrule
  \end{tabular*}
  \tablenote{Both models were trained at half resolution. Relative changes use unrounded errors for the fine-tuned TransMVSNet baseline. Negative values indicate improvement.}
\end{table}

\begin{figure}[t]
  \centering
  \includegraphics[width=\columnwidth]{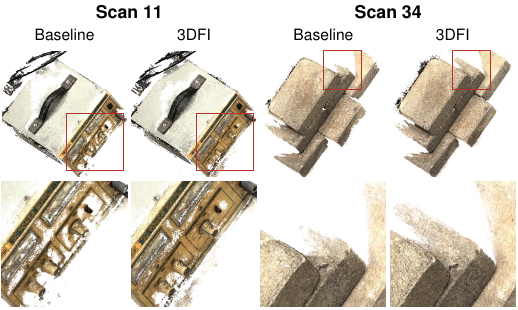}
  \caption{Qualitative comparison on DTU Scan 11 and Scan 34. Top: full point clouds from Baseline (fine-tuned TransMVSNet) and 3DFI (our cross-view attention replacement). Bottom: enlarged regions marked by the red boxes.}
  \label{fig:dtu-qualitative}
\end{figure}

\subsection{Transfer to Multi-View Stereo on DTU}
To investigate the transferability of 3DFI beyond voxel reconstruction, we integrate its interaction design into a multi-view stereo pipeline. On DTU~\cite{jensen2014dtu}, TransMVSNet~\cite{ding2022transmvsnet} estimates depth maps and fuses them into a point cloud. We replace the cross-view attention in its feature matching transformer (FMT). Shared queries read each stage-1 FeatureNet map into a $16^3$ lattice. After regular and shifted window attention, a gated residual update writes the features back to each image grid. We retain the top-down pathway, calibrated cost volumes, and depth estimation stages.

We initialize the retained layers of both models from the same released TransMVSNet checkpoint and fine-tune with five views, identical splits, and the same training schedule. The replacement adds 0.32M parameters. We select checkpoints on the validation set and evaluate the same pair at half and full resolution. Using DTUeval-python in point-cloud mode, we average the accuracy and completeness errors equally over the 22 test scans and report their arithmetic mean as the overall error.

Table~\ref{tab:dtu-transfer} reveals a trade-off between coverage and precision at both resolutions. At full resolution, the completeness error falls by 16.76\%, while the accuracy error rises by 10.42\%. Together, these changes reduce the overall error by 5.06\%. Both models benefit from evaluating the half-resolution checkpoints at full resolution. Fig.~\ref{fig:dtu-qualitative} shows the reconstructed surfaces for scans 11 and 34.

\section{Ablation and Model Analysis}

We first examine whether a shared query attends to corresponding object regions across views. We then vary the interaction pattern, grid resolution, and detail branch with two image encoders to assess how these design choices affect reconstruction.

\begin{figure}[t]
  \centering
  \includegraphics[width=\columnwidth]{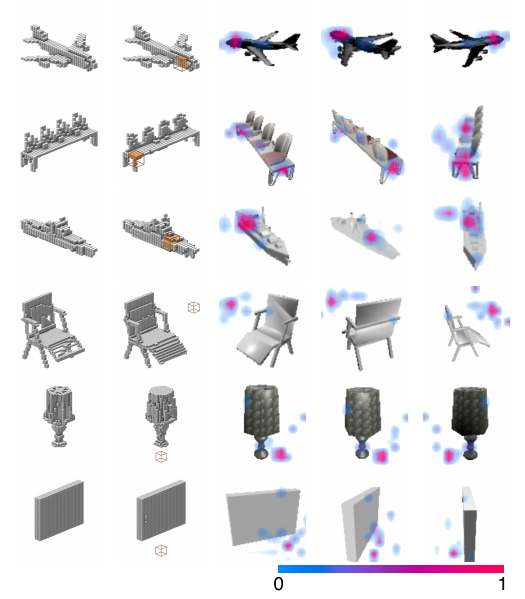}
  \caption{3DFI+ reconstructions and query attention for six ShapeNet test objects. The checkpoint was trained and evaluated with eight views. Each row shows ground-truth voxels, the reconstruction with its selected query box, and attention over the first three of the eight RGB input views. The reconstruction occupies part of the selected query cell in the first three rows and leaves it empty in the last three. Orange voxels mark occupied locations within the query box. We normalize each head-averaged attention map by its own peak.}
  \label{fig:canvex-qualitative-attention}
\end{figure}

\subsection{Spatial Grounding of Canonical Queries}
\label{sec:analysis-grounding}
The attention maps in Fig.~\ref{fig:canvex-qualitative-attention} come from the initial per-view read, before features interact across views. In the examples shown, queries associated with cells containing predicted occupied voxels concentrate attention on the object across the displayed views. For the airplane, whose reconstruction preserves a coherent silhouette, the strongest responses closely follow the image region corresponding to the selected 3D cell. For objects with more intricate geometry, responses can spread across several image regions while remaining largely on the object. When the selected cell contains no predicted occupied voxels, the strongest responses tend to fall on the background.

These examples provide qualitative evidence that shared queries can retrieve features from related image regions across views. The diffuse responses on complex shapes suggest that the spatial correspondence remains approximate.

\subsection{Cross-View Interaction Designs}\label{sec:analysis-interaction}
\begin{figure}[t]
  \centering
  \includegraphics[width=\columnwidth]{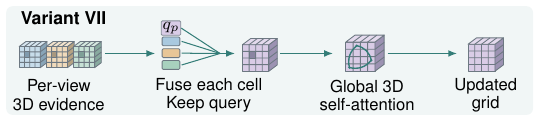}
  \caption{Fusion and spatial interaction in Variant VII. At each canonical cell $p$, the shared query $q_p$ gathers the evidence at that cell across views. The updated queries form a fused grid for global spatial self-attention.}
  \label{fig:interaction-designs}
\end{figure}

Table~\ref{tab:canvex-variants} compares seven variants with the full model under three-view evaluation. Fig.~\ref{fig:interaction-designs} illustrates the alternative fusion order in Variant VII.

\begin{table}[t]
  \centering
  \caption{Component ablations on ShapeNet with three input views (IoU~$\uparrow$).}
  \label{tab:canvex-variants}
  \scriptsize
  \setlength{\tabcolsep}{1.5pt}
  \begin{tabular*}{\columnwidth}{@{\extracolsep{\fill}}l|*{8}{c}@{}}
    \noalign{\hrule height .8pt}
    \textbf{Component} & \textbf{I} & \textbf{II} & \textbf{III} & \textbf{IV} & \textbf{V} & \textbf{VI} & \textbf{VII} & \textbf{Full} \\
    \hline
    Interaction & None & Fixed & Shuffled & Shift & Shift & Shift & Global & Shift \\
    Query grid & $8^3$ & $8^3$ & $8^3$ & $4^3$ & $4^3$ & $8^3$ & $8^3$ & $8^3$ \\
    Decoder entry & $8^3$ & $8^3$ & $8^3$ & $4^3$ & $8^3$ & $8^3$ & $8^3$ & $8^3$ \\
    CNN detail path & $\checkmark$ & $\checkmark$ & $\checkmark$ & $\checkmark$ & $\checkmark$ & $\times$ & $\checkmark$ & $\checkmark$ \\
    \hline
    Params (M) & 21.67 & 35.85 & 35.85 & 54.91 & 36.17 & 26.10 & 43.93 & 35.85 \\
    \hline
    3DFI & 0.7960 & 0.7982 & 0.7969 & 0.7790 & 0.7836 & 0.7904 & 0.7967 & \textbf{0.7989} \\
    3DFI (DeiT) & 0.7685 & 0.7692 & 0.7689 & 0.7526 & 0.7570 & 0.7700 & 0.7679 & \textbf{0.7711} \\
    \noalign{\hrule height .8pt}
  \end{tabular*}
  \tablenote{Trainable parameter counts exclude the image backbone. IoU is evaluated at a threshold of 0.4 on all 8,770 test objects. Variant V uses the voxel-AE-matched decoder interface.}
\end{table}

The full model uses regular windows in the first block and shifts them in the second (Shift in Table~\ref{tab:canvex-variants}). Variant I removes both local interaction blocks while retaining per-view retrieval and view fusion. Variant II keeps the same windows in both blocks (Fixed), and Variant III shuffles window membership (Shuffled). The shuffled control applies the same spatial permutation to every view and reverses it after exchange. It preserves the same query indices across views and the group size while disrupting spatial adjacency within windows.

Both encoders yield the same performance ordering for these four settings, from shifted windows to fixed windows, shuffled windows, and no local interaction. The first three settings have identical parameter counts. Removing both blocks reduces the parameter count by 14.18M, so the parameter-matched comparison between Variants II and III offers a more direct test of spatial locality. Both variants allow a token to attend to the other views of its own cell. The fixed partition also groups spatially neighboring cells and outperforms shuffled groups by 0.13 percentage points with DINOv2 and 0.03 with DeiT. These small but consistent gains support the use of spatially coherent neighborhoods.

The shift changes which cells can communicate across successive blocks. Two adjacent cells on opposite sides of a window boundary remain separated throughout Variant II. In the full model, the second block can connect them after each has gathered evidence from its original neighborhood. Shifting improves IoU over Variant II by 0.07 percentage points with DINOv2 and 0.19 with DeiT, indicating that its individual contribution is modest.

In 3DFI, each $2^3$ window groups $8V$ tokens across views and neighboring positions. The updates are restored to the $V$ view-specific grids before views are fused. Variant VII (Global) first groups the shared query $q_p$ with the $V$ view tokens at the same cell $p$. The per-cell update produces one fused query $q_p^*$, and the $8^3$ fused queries then attend to one another globally.

With the same CNN branch and $8^3$ decoder entry, the full model uses 8.08M fewer trainable parameters than Variant VII and improves IoU by 0.22 percentage points with DINOv2 and 0.32 with DeiT. This comparison evaluates fusion order and attention extent jointly, so it cannot isolate their individual effects.

The distinction matters when neighboring cells receive useful evidence from different views. In Variant VII, a neighboring cell accesses a single representation that has already aggregated the view tokens. Local interaction gives that cell access to each view separately. Even Variant II, which keeps the same partition across blocks, scores above Variant VII with both encoders. This comparison suggests that the advantage over early fusion extends beyond the choice of a shifted partition.

\subsection{Query Grid Resolution}
\label{sec:analysis-resolution}
Variants IV and V reduce the query grid from $8^3$ to $4^3$ while keeping the feature width, window size, and interaction depth fixed. Variant IV retains the original $4^3$ decoder stage. Variant V projects the features to 96 channels and upsamples them to the $8^3$ decoder interface selected in Section~\ref{sec:decoder-interface-study}.

With both encoders, Variant V improves on Variant IV despite using fewer parameters. It still trails the full model by 1.53 percentage points with DINOv2 and 1.41 with DeiT. Thus, increasing the grid resolution only at the decoder input does not recover the performance of interacting at $8^3$ throughout.

The voxel AE probes the decoder when input geometry is known. In RGB reconstruction, the query grid also determines how many locations independently retrieve image evidence. Variant V upsamples to 512 decoder locations, with 64 queries retrieving image evidence before fusion. The full model retrieves image evidence independently at all 512 query locations.

\begin{table}[t]
  \centering
  \caption{Encoder replacement and fusion integration on ShapeNet with three input views.}
  \label{tab:canvex-encoders}
  \footnotesize
  \setlength{\tabcolsep}{1.5pt}
  \begin{tabular*}{\columnwidth}{@{\extracolsep{\fill}}llrrr@{}}
    \noalign{\hrule height .8pt}
    \textbf{Model} & \textbf{Changes} & \textbf{Base IoU} & \textbf{New IoU} $\uparrow$ & \textbf{Rank} \\
    \hline
    \multirow{3}{*}{3DFI} & DeiT~\cite{touvron2021deit} & \multirow{3}{*}{0.7989} & 0.7711 ($\downarrow$2.78) & 1 \\
    & CLIP~\cite{radford2021clip} & & 0.7643 ($\downarrow$3.46) & 2 \\
    & MAE~\cite{he2022mae} & & 0.7727 ($\downarrow$2.62) & 1 \\
    \hline
    LRGT~\cite{Long-Range-Group-trans} & $-8.12$M & 0.7590 & 0.7739 ($\uparrow$1.49) & 1 \\
    Pix2Vox++~\cite{xie_pix2vox_2020} & $+0.40$M & 0.704 & 0.7188 ($\uparrow$1.48) & 13 \\
    \noalign{\hrule height .8pt}
  \end{tabular*}
  \tablenote{Changes indicate encoder replacements or net changes in trainable parameters (M). Parentheses give IoU differences in percentage points. Ranks indicate the position each variant would occupy among the 20 external baselines reporting three-view IoU in Table~\ref{tab:shapenet-main}.}
\end{table}

\subsection{CNN Detail Retrieval}
\label{sec:analysis-detail}
Variant VI sends the fused grid directly to the decoder projection. Omitting the CNN branch saves 9.75M parameters and lowers IoU by 0.85 percentage points with DINOv2 and 0.11 with DeiT. The benefit of retrieving local image details therefore varies with the encoder.

The comparison also puts the encoder results in context. Without the detail branch, the DINOv2 model still exceeds the full DeiT model by 1.93 percentage points. Thus, the larger gain from detail retrieval with DINOv2 accounts for only part of the gap between the two full models. Because Variant VI removes both the CNN and the gated read, it does not establish how much each contributes individually.

\subsection{Encoder Replacement and Fusion Integration}

\subsubsection{Encoder Replacement}
To test compatibility with different image backbones, we replace the reference DINOv2 ViT-B/14 encoder with DeiT-B/16~\cite{touvron2021deit}, CLIP ViT-B/16~\cite{radford2021clip}, and MAE ViT-B/16~\cite{he2022mae} (Table~\ref{tab:canvex-encoders}). Each backbone supplies a grid of patch tokens to the same learned $8^3$ queries. The canonical neighborhood definition, view fusion, CNN detail retrieval, and the $8^3$-entry decoder retain the same architecture across variants.

DINOv2 yields the highest three-view IoU. The comparison includes differences in patch density and input normalization as well as pretraining. Even with DeiT or MAE, 3DFI exceeds all 20 external baselines reporting three-view IoU in Table~\ref{tab:shapenet-main}.
\subsubsection{Integration into Existing Voxel Reconstruction Models}
For LRGT~\cite{Long-Range-Group-trans}, we retain the LGA encoder and replace the similar-token merger with 3DFI. A projection to 96 channels connects the fused grid directly to the $8^3$ decoder stage. This bypasses the learned $4^3$ query read and initial upsampling stage while preserving the remaining decoder layers.
The replacement reduces the trainable parameter count by 8.12M. The gain over published LRGT reflects both the fusion module and the revised decoder interface.

Pix2Vox++~\cite{xie_pix2vox_2020} already provides a separate $8^3$ feature grid for each view. We insert only the two local interaction blocks at that stage, leaving the decoder, context-aware merger, and refiner intact. Despite opposite changes in parameter count, the two integrations yield nearly identical IoU gains over their respective published baselines (Table~\ref{tab:canvex-encoders}).

\begin{table}[t]
\centering
\caption{ShapeNet IoU by training and test view counts for 3DFI (DeiT).}
\label{tab:view-sweep}
\scriptsize
\setlength{\tabcolsep}{1.5pt}
\renewcommand{\arraystretch}{1.10}
\definecolor{viewblue}{HTML}{43789A}
\begin{tabular*}{\columnwidth}{@{\extracolsep{\fill}}c*{9}{c}}
\noalign{\hrule height .8pt}
\multirow{2}{*}{Train} & \multicolumn{9}{c}{Test views} \\
\cline{2-10}
 & 1 & 2 & 3 & 4 & 5 & 8 & 12 & 16 & 20 \\
\hline
1 & \cellcolor{viewblue!12}0.7174 & 0.7312 & 0.7358 & 0.7370 & 0.7372 & 0.7371 & 0.7355 & 0.7351 & 0.7339 \\
2 & \cellcolor{viewblue!23}\bfseries 0.7187 & \cellcolor{viewblue!12}0.7523 & 0.7634 & 0.7680 & 0.7712 & 0.7743 & 0.7755 & 0.7758 & 0.7751 \\
3 & \cellcolor{viewblue!12}0.7144 & \cellcolor{viewblue!23}\bfseries 0.7570 & \cellcolor{viewblue!12}0.7711 & \cellcolor{viewblue!12}0.7774 & \cellcolor{viewblue!12}0.7816 & 0.7870 & 0.7895 & 0.7909 & 0.7910 \\
4 & 0.7058 & \cellcolor{viewblue!12}0.7565 & \cellcolor{viewblue!23}\bfseries 0.7733 & \cellcolor{viewblue!23}\bfseries 0.7813 & \cellcolor{viewblue!23}\bfseries 0.7863 & \cellcolor{viewblue!12}0.7928 & 0.7966 & 0.7984 & 0.7991 \\
5 & 0.6888 & 0.7507 & \cellcolor{viewblue!12}0.7703 & \cellcolor{viewblue!12}0.7796 & \cellcolor{viewblue!12}0.7859 & \cellcolor{viewblue!12}0.7946 & \cellcolor{viewblue!12}0.7988 & \cellcolor{viewblue!12}0.8011 & 0.8020 \\
8 & 0.6394 & 0.7313 & 0.7602 & 0.7737 & \cellcolor{viewblue!12}0.7840 & \cellcolor{viewblue!23}\bfseries 0.7961 & \cellcolor{viewblue!23}\bfseries 0.8028 & \cellcolor{viewblue!23}\bfseries 0.8061 & \cellcolor{viewblue!23}\bfseries 0.8073 \\
12 & 0.5449 & 0.6821 & 0.7295 & 0.7524 & 0.7705 & 0.7902 & \cellcolor{viewblue!12}0.8000 & \cellcolor{viewblue!12}0.8048 & \cellcolor{viewblue!12}0.8070 \\
16 & 0.4851 & 0.6376 & 0.6977 & 0.7273 & 0.7539 & 0.7815 & 0.7935 & 0.8000 & \cellcolor{viewblue!12}0.8034 \\
20 & 0.4488 & 0.6009 & 0.6661 & 0.6993 & 0.7338 & 0.7693 & 0.7859 & 0.7942 & 0.7986 \\
\noalign{\hrule height .8pt}
\end{tabular*}
\tablenote{All results use DeiT-B/16 as the image encoder. Bold marks the highest IoU in each column. Lighter shading marks other scores within 0.005 of the best.}
\end{table}

\subsection{Sensitivity to Training View Count}
\label{sec:analysis-views}
We run the sweep with DeiT, which reduces eight-view training time by roughly one third at the same epoch count. At $224\times224$ resolution, its $14\times14$ token grid also gives the query bank fewer tokens to process than the $16\times16$ grid of DINOv2.

Table~\ref{tab:view-sweep} compares 3DFI (DeiT) models trained with different fixed view counts at each test view count. The training view count that yields the highest IoU differs from the test view count in seven of the nine settings. Models trained with two and three views perform best at one and two test views, respectively. The four-view model leads at three to five test views, and the eight-view model leads at all tested counts from eight to twenty. The two DINOv2 models in Table~\ref{tab:shapenet-main} exhibit the same general trend, with training on fewer views favoring sparse inputs and training on more views benefiting larger input sets.

The cost of a mismatch is asymmetric. Increasing the training count from eight to twelve views changes IoU by only 0.03 percentage points at twenty test views, yet reduces it by 9.45 points at a single test view. Conversely, the three-view model continues to improve as additional views become available, although it trails the eight-view model at larger input counts. When the number of available images varies, performance at the smallest expected input count is therefore an important consideration in choosing a checkpoint.

A simpler choice also works across the full range. Using the three-view DeiT model for one to five inputs and the eight-view DeiT model for eight to twenty inputs exceeds the IoU of every external baseline in Table~\ref{tab:shapenet-main} at each tested view count.

\begin{table}[t]
  \centering
  \caption{Reconstruction performance and computational cost at three input views.}
  \label{tab:computational-cost}
  \footnotesize
  \setlength{\tabcolsep}{2pt}
  \begin{tabular*}{\columnwidth}{@{\extracolsep{\fill}}lccc@{}}
    \noalign{\hrule height .8pt}
    \textbf{Method} & \textbf{Params} & \textbf{FLOPs} & \textbf{IoU} \\
    \hline
    Pix2Vox++~\cite{xie_pix2vox_2020} & 114.24M & $1.34\times10^{11}$ & 0.704 \\
    LegoFormer~\cite{yagubbayli2022legoformertransformersblockbyblockmultiview} & 111.70M & $0.81\times10^{11}$ & 0.679 \\
    3D-RETR~\cite{3d-retr} & 162.51M & $1.34\times10^{11}$ & 0.716 \\
    GARNet~\cite{zhu_garnet_2023} & 63.39M & $1.06\times10^{11}$ & 0.716 \\
    UMIFormer~\cite{10378126} & 179.25M & $2.02\times10^{11}$ & 0.7518 \\
    LRGT~\cite{Long-Range-Group-trans} & 129.77M & $1.19\times10^{11}$ & 0.7590 \\
    M3RCS~\cite{li2026m3rcs} & 158.47M & $1.47\times10^{11}$ & 0.7688 \\
    \hline
    3DFI & 122.43M & $2.48\times10^{11}$ & \textbf{0.7989} \\
    \noalign{\hrule height .8pt}
  \end{tabular*}
  \tablenote{The 3DFI parameter count includes trainable weights. Baseline values are quoted from Li \emph{et al.}~\cite[Table~VIII]{li2026m3rcs}.}
\end{table}

\subsection{Computational Cost}
\label{sec:analysis-cost}
Table~\ref{tab:computational-cost} compares the cost of three-view reconstruction. We profile 3DFI with three $224\times224$ images of one object. Published FLOP counts may use different conventions.

The reconstruction model has 122.43 million trainable parameters. The image encoder accounts for 86.58 million, the 3D interaction and fusion layers for 24.69 million, the CNN detail branch including its attention projections for 9.75 million, and the voxel decoder for 1.41 million.

Starting at $8^3$ allows the 3DFI decoder to omit the initial query and upsampling stages used in LRGT~\cite{Long-Range-Group-trans}. In our implementation, the decoder has 1.41 million trainable parameters, compared with 29.80 million for the original LRGT decoder. The decoder accounts for only 0.91\% of the measured FLOPs. Most computation occurs in the image encoder and the fusion module, which includes CNN detail retrieval.

The model uses fewer parameters than LRGT and M3RCS, while its reported FLOP count is higher. Encoding each input image independently and attending jointly to features from all views in each window increase the workload as the number of views grows. This computational trade-off is important for applications with larger view budgets.

\section{Conclusion}
We introduced 3D Feature Interaction (3DFI) for multi-view voxel reconstruction. Shared learned queries establish canonical feature grids from unposed images. Local attention jointly processes features across views and neighboring 3D locations before view fusion, and gated retrieval incorporates fine-grained image details into the fused representation. On ShapeNet, 3DFI and 3DFI+ together achieve the highest IoU among the compared methods across all nine evaluated view counts. Controlled experiments support the use of spatially coherent interaction neighborhoods and a finer query grid.

Reconstruction quality remains sensitive to view selection, and the full model has a higher reported FLOP count than the compared voxel reconstruction baselines. Integration into LRGT and Pix2Vox++ improves voxel reconstruction accuracy. Adaptation to TransMVSNet reduces overall point-cloud error on DTU through improved completeness, accompanied by increased accuracy error. These experiments demonstrate the transferability of the interaction design across different reconstruction architectures and tasks.

\bibliographystyle{IEEEtran}
\bibliography{references}

\end{document}